\documentclass[a4paper,twoside]{article}

\usepackage{epsfig}
\usepackage{subcaption}
\usepackage{calc}
\usepackage{amssymb}
\usepackage{amstext}
\usepackage{amsmath}
\usepackage{amsthm}
\usepackage{multicol}
\usepackage{pslatex}
\usepackage{apalike}
\usepackage{algorithm2e}
\usepackage[bottom]{footmisc}
\usepackage{SCITEPRESS}     
\usepackage{xcolor}
\usepackage{hyperref}
\definecolor{darkblue}{rgb}{0,0,0.5}
\hypersetup{
  colorlinks=true,
  citecolor=darkblue,
  linkcolor=darkblue,
  urlcolor=darkblue
}
\usepackage{times}
\usepackage{latexsym}
\usepackage{enumitem}
\usepackage[T1]{fontenc}

\usepackage[utf8]{inputenc}
\usepackage{float}
\usepackage{microtype}

\usepackage{inconsolata}
\usepackage{graphicx}
\usepackage{booktabs}
\usepackage{graphicx}
\usepackage{booktabs}
\usepackage{amsmath}
\usepackage{amssymb}
\usepackage{tcolorbox}
\tcbuselibrary{breakable}

\begin{document}

\title{Right Format, Wrong Value: \\Diagnosing Argument Failures in LLM Tool Use}

\author{
\authorname{
Akiharu Esashi\sup{1}\orcidAuthor{0009-0001-6802-336X},
Pawissanutt Lertpongrujikorn\sup{2}\orcidAuthor{0009-0003-4106-2347},
Mohsen Amini Salehi\sup{1}\orcidAuthor{0000-0002-7020-3810}
}
\affiliation{\sup{1}HPCC Lab, University of North Texas, Denton, Texas, USA}
\affiliation{\sup{2}Connected Analytic Services, Plano, Texas, USA}
\email{\{akiharu.esashi, mohsen.aminisalehi\}@unt.edu, wis.lertpongrujikorn@connectedanalyticservices.com
}
}



\abstract{Large language models use tools to turn language into action, but choosing the right tool does not guarantee the right action. A tool call can execute successfully yet fail to fulfill the user’s request because its arguments specify the wrong values. Reliable tool use requires correct arguments, yet aggregate tool-call accuracy obscures whether failures arise from schema violations or incorrect argument values. We present an argument-level diagnostic study that separates these sources of failure and examines what improvements in accuracy actually repair. Across 25 models, schema enforcement removes nearly all structural failures, yet substantial argument errors remain. Our parameter-level attribution across eight models shows that 83\% of diagnosable schema-valid failures contain incorrect values. To further investigate these failures, we conduct a case study on Llama-3.1-8B-Instruct, examining whether upcoming value errors are predictable and whether activation steering repairs them. Value correctness is predictable before generation, but this signal generalizes poorly across argument structures. Steering improves aggregate argument accuracy, but type repairs account for the net gain, with no improvement in value failures. These findings identify incorrect values as the dominant residual failure and demonstrate why argument-level attribution is needed to distinguish structural improvements from semantic repair. Together, this analysis contributes an argument-level diagnostic framework that localizes dominant argument error types and guides methods toward reliable tool use.}

\onecolumn \maketitle \normalsize \setcounter{footnote}{0} \vfill

\begingroup
\renewcommand{\thefootnote}{}
\footnotetext{Accepted Preprint at the 19th International Conference on Agents and Artificial Intelligence (ICAART 2027).}
\endgroup

\section{Introduction}
\label{sec:intro}
\begin{figure*}[t]
  \vspace{-15mm}
  \centering
  \includegraphics[width=0.97\textwidth]{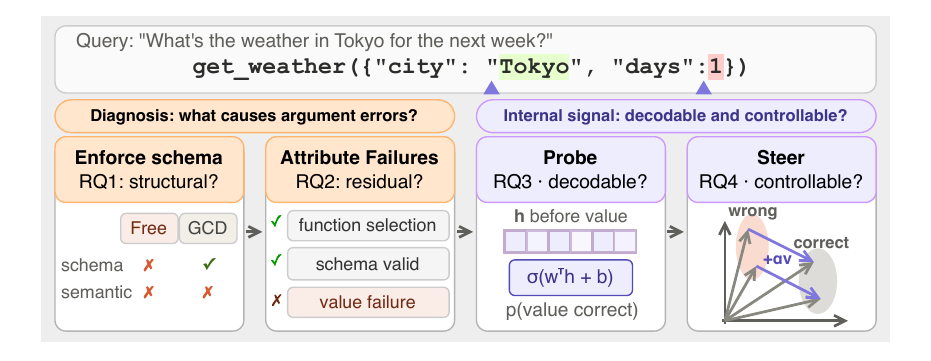}
    \caption{Overview of our argument error analysis. We ask how much schema enforcement resolves (RQ1), what errors remain (RQ2), whether value correctness is decodable before generation (RQ3), and whether decodability translates into controllability (RQ4).}
  \label{fig:overview}
  \vspace{-3mm}
\end{figure*}

Large language models (LLMs) use tools to retrieve external information and execute operations on behalf of users~\cite{qu2025tool}. Reliable tool use requires selecting the appropriate tool and supplying arguments that faithfully express the intended task. The tool determines the operation; its arguments determine what that operation actually does. A weather tool called with the wrong location, for example, may execute successfully while failing to fulfill the request. Argument correctness is therefore essential to translating the intent of a task into successful action.

Despite progress in tool selection and multi-step coordination, argument construction is often cited as a remaining source of failure~\cite{wang2024gta,zhong2025complexfuncbench,xiong-etal-2025-butterfly,esashi2026action}. Yet identifying argument generation as a bottleneck does not explain where it fails or what would improve it. Evaluating at the tool-call level leaves argument failures entangled with tool-selection errors and other stages of task execution~\cite{qi2026brief,kumar2026meta}. Thus, a targeted argument-level analysis is needed to isolate argument failures and identify the capabilities that correction methods must address.

Within argument generation, a central distinction is between \emph{schema validity} and \emph{semantic value correctness}. Schema validity requires arguments to follow the tool schema's specified key names, data types, and output structure, whereas semantic value correctness requires their values to satisfy the task intent. A location argument, for example, may have the required string type while naming the wrong city. Schema violations and incorrect values require different remedies, yet aggregate argument accuracy alone does not distinguish them. Likewise, higher argument accuracy may result from fixing format and types without improving value correctness. Separating these outcomes is therefore necessary to identify what needs improvement and assess whether a method addresses it.

In this paper, we present a controlled, argument-level diagnostic study of failures in LLM tool use. We examine what schema enforcement resolves and which argument errors remain. We hold tool selection fixed across decoding conditions to isolate the effect of schema enforcement and evaluate each parameter independently to identify the argument errors that remain. Building on this diagnosis, we conduct a focused case study of Llama-3.1-8B-Instruct, using probing to characterize pre-value predictive signals and error attribution to examine what activation steering repairs. The case study illustrates why aggregated accuracy alone does not establish improved argument value correctness.

Our first two research questions establish the failure diagnosis; the remaining two examine predictive signals and intervention outcomes associated with the diagnosed value errors. The rest of the paper is organized sequentially by these research questions (Figure~\ref{fig:overview}):
\begin{itemize}[leftmargin=*,itemsep=-1pt,topsep=2pt]
\item \textbf{RQ1: How much argument-generation failure is recoverable by structural repair alone?} (\S\ref{sec:eval1:gta}) We hold tool selection and argument values fixed and enforce only the tool schema, measuring the accuracy attributable purely to structural violations.
\item \textbf{RQ2: What errors dominate after schema enforcement?} (\S\ref{sec:eval1:bfcl}) We analyze failed calls at the argument level to identify their main sources of remaining error after schema is enforced.
\item \textbf{RQ3: Is argument value correctness decodable before generation?} (\S\ref{sec:probe}) We ask whether the model's internal state signals an upcoming argument error before generation. We test this using probing: training a simple predictor on internal states at the token position before value generation.
\item \textbf{RQ4: Does decodability translate into controllability?} (\S\ref{sec:steering}) Given that internal states predict upcoming argument errors, can we use this information to help the model generate correct arguments? We test this through activation steering, which adjusts internal states toward patterns associated with correct arguments at test time.
\end{itemize}

Together, these argument-level analyses identify which argument errors dominate, whether the model's internal states signal them before generation, and whether steering corrects their values or only their structure. This provides a detailed understanding of argument failures and what future methods must improve. Our contributions are threefold:

\begin{enumerate}[leftmargin=*,itemsep=-1pt,topsep=2pt]

\item \textbf{Controlled diagnosis of argument failures.}
 We isolate the effect of schema enforcement from changes in tool selection and show that substantial argument failures remain after structural violations are nearly eliminated.

\item \textbf{Parameter-level attribution of residual errors.}
 We extend existing benchmarks to evaluate parameters independently. This analysis identifies incorrect values in 83\% of diagnosable schema-valid failures, with value-only errors forming a majority for every evaluated model.

\item \textbf{Diagnostic analysis of predictive signals and apparent repairs. }
 We use probing and steering to investigate the diagnosed value failures. Predictive readouts transfer poorly across argument structures, and steering-induced accuracy gains can arise from type repairs without net improvement in value-only failures.
\end{enumerate}

\section{Related Work}
\label{sec:relatedwork}

\subsection{Argument Generation and Failure Analysis}
\label{sec:rw:bottleneck}

Tool-learning methods such as Toolformer, ToolLLM, and Gorilla have advanced API invocation and function selection by LLMs through model training with specialized datasets and prompting~\cite{schick2023toolformer,qin2024toolllm,patil2024gorilla}. Correct tool selection, however, does not ensure that its arguments fulfill the requested task. GTA identifies argument prediction as a substantial limitation, motivating evaluation beyond aggregate tool-call accuracy~\cite{wang2024gta}.

Existing work examines several dimensions of argument failure. ComplexFuncBench distinguishes error categories and analyzes difficulties involving parameter extraction, reasoning, and dependencies~\cite{zhong2025complexfuncbench}. Butterfly Effects develops a parameter-failure taxonomy and specifically investigates sensitivity to input perturbations~\cite{xiong-etal-2025-butterfly}. ParamBench grades parameter-generation difficulty by nesting, dependencies between fields, and value derivation across calls~\cite{yu2026getting}. API-Bank and ToolACE further evaluate tool-calling correctness by considering both structural and semantic requirements at the tool-call level~\cite{li2023api,liu2025toolace}.

These studies characterize argument failures and their associated difficulties. We extend this work through a controlled, argument-level analysis: holding tool selection fixed isolates argument generation from other stages of tool use. Comparing generation with and without schema enforcement and attributing remaining failures to individual arguments reveals what structural constraints resolve and which semantic value errors further correction methods must address.

\subsection{Internal Signals and Activation Interventions in LLM Tool Use}
\label{sec:rw:representations}
Another line of recent work investigates the causal role of hidden states in tool use and intervenes on these states to influence model behavior at inference time, without updating model weights.
Prior work probes internal model states to predict whether tools are needed or which tool to select, and uses prefilling or activation steering to guide these decisions~\cite{sun2026llm,wu2026tool}. Steering tool selection, however, does not demonstrate that argument values can be repaired: \cite{wu2026tool} report unsuccessful argument steering. For arguments, \cite{ke2026few} probe reference mismatches from completed-call representations, while \cite{yu2026getting} probe correctness before value emission to filter training data and candidate selection.

We extend this work by probing upcoming argument value correctness before generation and examining how these readouts transfer across argument data type structures. We then test whether steering correctness-associated activations improves generated values. Separating semantic from structural repairs distinguishes the ability to predict value errors from the ability to correct them and reveals what accuracy gains can reflect.

\section{Problem Setup}
\label{sec:setup}


Let $\mathcal{T}$ be a set of tools, each tool $t \in \mathcal{T}$ with a schema $S_t$ declaring its argument keys, types, and required keys. Given a query $q$ (and optional interaction history), a model produces a call $c = (t, a)$ with argument dictionary $a = \{(k_i, v_i)\}_{i=1}^{n}$. Let $c^{*} = (t^{*}, a^{*})$ denote the reference call; tool selection is correct when $t = t^{*}$. Conditional on the selected tool, we classify each argument output:
\begin{itemize}[nosep, leftmargin=*]
  \item \textbf{Schema error:} $a$ violates $S_t$ through malformed output, an undeclared key, a missing required field, or a data type violation.
  \item \textbf{Semantic value error:} $a$ satisfies $S_t$ but $a \not\equiv a^{*}$ under the benchmark's reference match relation.
  \item \textbf{Correct Argument:} $a$ satisfies $S_t$ and $a \equiv a^{*}$.
\end{itemize}

To test whether enforcing schema validity improves argument correctness, we compare two decoding conditions: unconstrained (U) and grammar-constrained (G) decoding~\cite{geng-etal-2023-grammar}. U generates arguments with standard decoding. G uses XGrammar~\cite{dong2025xgrammar} to restrict the allowable next tokens during generation according to a grammar derived from the tool schema, enforcing an output structure that substantially suppresses structural errors in tool calling.

\section{Diagnosing the Limits of Schema Enforcement in an Agentic Setting}
\label{sec:eval1}
\label{sec:eval1:gta}
\begin{table*}[t]
\vspace{-15mm}
\centering
\fontsize{7}{8}\selectfont
\setlength{\tabcolsep}{1.6pt}
\captionsetup{skip=3pt}
\begin{tabular}{@{}lrrrrrrrc@{}}
\toprule
& \multicolumn{2}{c}{\textbf{Struct. failures}}
& \textbf{ToolAcc}
& \multicolumn{2}{c}{\textbf{ArgAcc}}
& \multicolumn{2}{c}{\textbf{CondArgAcc}}
& \textbf{ArgAcc $\Delta$ pp [95\% CI]} \\
\cmidrule(lr){2-3}\cmidrule(lr){5-6}\cmidrule(lr){7-8}
\textbf{Models}
& \textbf{U} & \textbf{G} & \textbf{(\%)}
& \textbf{U (\%)} & \textbf{G (\%)}
& \textbf{U (\%)} & \textbf{G (\%)}
& \textbf{U → G} \\
\midrule
Gemma 3 4B I         & 345 &  2 & 27.29 & 0.00 &  7.00 &  0.00 & 25.66 & $+7.00$ [4.85, 9.29] \\
Gemma 3 12B I        & 324 &  9 & 38.06 & 0.00 & 12.03 &  0.00 & 31.60 & $+12.03$ [9.34, 14.97] \\
Gemma 3 27B I        & 322 &  0 & 40.75 & 0.00 & 13.82 &  0.00 & 33.92 & $+13.82$ [11.03, 16.75] \\
Llama 3.2 3B I       & 273 &  2 & 26.03 & 0.00 &  5.39 &  0.00 & 20.69 & $+5.39$ [3.55, 7.48] \\
Llama 3.1 8B I       & 193 &  2 & 26.03 & 4.13 &  9.87 & 15.86 & 37.93 & $+5.75$ [3.80, 7.88] \\
Ministral 3 3B I     & 152 &  0 & 17.06 & 0.00 & 13.82 &  0.00 & 81.05 & $+13.82$ [11.37, 16.79] \\
Ministral 3 8B I     & 147 &  0 & 15.44 & 0.00 & 12.03 &  0.00 & 77.91 & $+12.03$ [9.46, 14.93] \\
Mistral Small 3.1 24B I &  99 &  0 & 13.64 & 0.00 & 10.41 &  0.00 & 76.32 & $+10.41$ [8.00, 13.01] \\
OLMo 2 7B I          & 184 &  0 & 21.36 & 0.54 &  1.26 &  2.52 &  5.88 & $+0.72$ [0.17, 1.50] \\
OLMo 2 13B I         & 100 &  0 & 15.62 & 0.54 &  1.44 &  3.45 &  9.20 & $+0.90$ [0.18, 1.73] \\
OLMo 2 32B I         &  23 &  1 &  1.62 & 0.00 &  0.00 &  0.00 &  0.00 & $+0.00$ [0.00, 0.00] \\
Phi-4 Mini I         & 343 &  5 & 35.19 & 0.54 &  4.31 &  1.53 & 12.24 & $+3.77$ [2.27, 5.49] \\
Phi-4 14B I          & 191 &  1 & 25.31 & 0.00 &  9.87 &  0.00 & 39.01 & $+9.87$ [7.64, 12.32] \\
\midrule
\textbf{Instruction pooled (13)}
& \textbf{2,696} & \textbf{22} & \textbf{--}
& \textbf{0.44} & \textbf{7.79}
& \textbf{1.89} & \textbf{33.37}
& \textbf{$+7.35$} \\
\midrule
Gemma 3 4B B         & 350 & 50 & 22.08 & 0.00 & 0.90 &  0.00 &  4.07 & $+0.90$ [0.18, 1.90] \\
Gemma 3 12B B        & 275 &  9 & 23.70 & 0.90 & 7.00 &  3.79 & 29.55 & $+6.10$ [4.25, 8.27] \\
Gemma 3 27B B        & 250 &  4 & 19.75 & 0.00 & 8.44 &  0.00 & 42.73 & $+8.44$ [6.29, 10.81] \\
Llama 3.2 3B B       & 125 & 10 & 12.93 & 0.00 & 1.26 &  0.00 &  9.72 & $+1.26$ [0.37, 2.21] \\
Llama 3.1 8B B       & 220 & 12 & 22.44 & 0.00 & 4.31 &  0.00 & 19.20 & $+4.31$ [2.72, 6.02] \\
Ministral 3 3B B     &  21 &  2 &  1.97 & 0.36 & 1.08 & 18.18 & 54.55 & $+0.72$ [0.17, 1.48] \\
Ministral 3 8B B     &  38 &  3 &  5.92 & 1.62 & 3.23 & 27.27 & 54.55 & $+1.62$ [0.70, 2.75] \\
Ministral 3 14B B    &  74 &  0 & 11.49 & 2.69 & 4.85 & 23.44 & 42.19 & $+2.15$ [1.07, 3.45] \\
Mistral Small 3.1 24B B &  16 &  1 &  1.26 & 0.00 & 0.54 &  0.00 & 42.86 & $+0.54$ [0.00, 1.23] \\
OLMo 2 7B B          & 320 & 16 & 28.19 & 0.00 & 2.87 &  0.00 & 10.19 & $+2.87$ [1.58, 4.32] \\
OLMo 2 13B B         & 176 & 15 & 14.00 & 0.00 & 1.44 &  0.00 & 10.26 & $+1.44$ [0.54, 2.54] \\
OLMo 2 32B B         & 247 &  8 & 15.98 & 0.00 & 1.26 &  0.00 &  7.87 & $+1.26$ [0.37, 2.29] \\
\midrule
\textbf{Base pooled (12)}
& \textbf{2,112} & \textbf{130} & \textbf{--}
& \textbf{0.46} & \textbf{3.10}
& \textbf{3.10} & \textbf{20.68}
& \textbf{$+2.63$} \\
\midrule \midrule
\textbf{Overall (25)}
& \textbf{4,808} & \textbf{152} & \textbf{--}
& \textbf{0.45} & \textbf{5.54}
& \textbf{2.34} & \textbf{28.65}
& \textbf{$+5.08$} \\
\bottomrule
\end{tabular}

\caption{GTA results under unconstrained (U) and
grammar-constrained (G) argument decoding.
I/B denote instruction-tuned/base checkpoints.
ToolAcc is identical across conditions.
Summary rows sum structural failures, average ArgAcc across models, and compute CondArgAcc by pooling jointly correct predictions and correct-tool predictions across models. Gains are in percentage points,
with paired query-bootstrap 95\% confidence intervals
for individual checkpoints. Differences are computed
before rounding.}
\label{tab:gcd_full_metrics}
\vspace{-2mm}
\end{table*}


\vspace{1mm}
\noindent\textbf{RQ1: How much argument-generation failure is recoverable by structural repair alone?}
If structural errors account for most argument failures, grammar-constrained decoding (G) should recover most of the accuracy gap. This provides a direct test of whether enforcing the tool schema is sufficient for reliable argument generation.

\subsection{Methodology}
We use GTA~\cite{wang2024gta}, a general tool-agent benchmark that identifies argument prediction as a key limitation with 229 queries and 557 tool-call steps across 14 tools. 
We evaluate 25 open-weight models (3B--32B) from five model families (Gemma, Llama, Mistral, OLMo, and Phi), mostly as matched base and instruction-tuned pairs. At each step, the model receives the reference history and predicts the next call, so errors do not propagate across steps.

For each step, we cache the reasoning, selected tool, and argument draft from an unconstrained ReAct~\cite{yao2023react} call. U evaluates this draft directly. G regenerates only the arguments from the draft using a schema repair prompt under grammar-constrained decoding, instructing the model to fix structure without changing values. The comparison therefore isolates structural repair from changes in reasoning, tool selection, or argument content.

Following Section~\ref{sec:setup}, argument correctness requires an exact match of the complete reference dictionary ($a \equiv a^*$). We report \textsc{ToolAcc}, the rate of correct tool selection, and \textsc{ArgAcc}, the rate of jointly correct tools and arguments, both over all gold tool steps. Because \textsc{ArgAcc} measures joint tool-and-argument correctness, we report \textsc{CondArgAcc}: argument accuracy among correct-tool predictions, pooling counts across models. Structural errors are counted once per call; prompt details used in the experiment are in Appendix~\ref{app:minimal:gta-prompts}.

\subsection{Results and Interpretation}
\label{sec:eval1:works}
\label{sec:eval1:argacc}
Table~\ref{tab:gcd_full_metrics} reports pooled and per-model results with query-bootstrap confidence intervals. Constrained decoding removes 96.84\% of structural failures and raises mean \textsc{ArgAcc} by 5.08 percentage points. Since ToolAcc is identical across conditions, this gain reflects improved argument correctness. Gains occur across nearly all models; the remaining structural failures mostly involve repetition until truncation (Appendix~\ref{app:gcd:edgecase}). Near-zero \textsc{ArgAcc} under U matches the original GTA results for open-weight models. OLMo~2~32B~Instruct is an outlier because it frequently finalized answers before emitting a tool call under the ReAct protocol, leaving almost no calls to evaluate rather than indicating weaker argument generation.

Under G, pooled CondArgAcc reaches 28.65\%, leaving 71.35\% of correct-tool predictions with argument failures. Thus, nearly eliminating structural failures is insufficient for reliable argument generation. GTA's exact-match criterion does not distinguish incorrect values from omissions or acceptable alternatives absent from the reference. We therefore turn to finer-grained error attribution in \S\ref{sec:eval1:bfcl}.

\begin{tcolorbox}[colback=blue!10, colframe=blue!10, breakable, boxrule=0pt, arc=0pt, left=2pt, right=2pt, top=2pt, bottom=2pt]
\underline{\textbf{Takeaway}:} \emph{Structural repair alone recovers only a small share of argument accuracy: even with structural violations nearly eliminated, 71\% of correct-tool predictions still fail, so the dominant failure lies in argument content rather than format.}
\end{tcolorbox}

\section{Argument-Level Diagnosis of Residual Failures}
\label{sec:eval1:bfcl}

\begin{table*}[t]
\vspace{-10mm}
\centering
\small
\setlength{\tabcolsep}{4pt}
\begin{tabular}{@{}lrrrrrr@{}}
\toprule
& \multicolumn{3}{c}{\textbf{AST acceptance (\%)}}
& \multicolumn{3}{c}{\textbf{G failure composition (\%)}} \\
\cmidrule(lr){2-4}\cmidrule(lr){5-7}
\textbf{Model (Instruct)}
& \textbf{U}
& \textbf{G}
& \textbf{$\Delta$ pp}
& \textbf{Value-only}
& \textbf{Value-plus-other}
& \textbf{Non-value} \\
\midrule
Llama 3.1 8B          & 76.78 & 76.16 & $-0.63$  & 83.16 &  7.49 &  9.36 \\
Phi-4 14B             & 85.11 & 85.04 & $-0.06$  & 72.57 & 11.81 & 15.61 \\
OLMo 2 7B             & 49.62 & 63.39 & $+13.77$ & 82.04 &  7.94 & 10.02 \\
Gemma 3 4B            & 78.91 & 78.10 & $-0.81$  & 60.40 & 13.29 & 26.30 \\
Gemma 3 12B           & 85.17 & 82.29 & $-2.88$  & 66.19 & 12.59 & 21.22 \\
Ministral 3 8B        & 67.83 & 82.60 & $+14.77$ & 73.36 &  8.76 & 17.88 \\
Mistral Small 3.1 24B & 87.05 & 85.92 & $-1.13$  & 68.75 & 12.05 & 19.20 \\
Gemma 3 27B           & 87.23 & 84.67 & $-2.57$  & 57.20 & 13.58 & 29.22 \\
\midrule
\textbf{Pooled (8)}
& \textbf{77.21}
& \textbf{79.77}
& \textbf{$+2.56$}
& \textbf{72.21}
& \textbf{10.45}
& \textbf{17.34} \\
\bottomrule
\end{tabular}
\caption{BFCL results under unconstrained (U) and grammar-constrained (G) decoding, with 1,598 calls per model and condition. Failure shares partition each model's schema-valid, diagnosable G failures ($F_m$). The pooled row combines counts across models. Gains are in percentage points.}
\label{tab:bfcl_main}
\end{table*}

\textbf{RQ2: What errors dominate after schema enforcement?}
The \S\ref{sec:eval1:gta} results establish that schema enforcement is insufficient, but aggregate accuracy does not explain the remaining failures. Distinguishing incorrect values from omissions and other reference mismatches is necessary to identify what must improve beyond schema compliance. We therefore analyze schema-valid failures at the argument level.

\subsection{Methodology}
\vspace{1mm}
\noindent
\textbf{Evaluation setup.} We use the Berkeley Function Calling Leaderboard (BFCL; \cite{pmlr-v267-patil25a}) for a controlled evaluation of argument generation given the correct tool. For each query, we provide the user request and only the documentation of the reference function $t^{*}$. This removes selection among candidate tools, isolating the model's ability to generate arguments for the supplied function.

BFCL's Abstract Syntax Tree (AST)-based evaluation checks argument types and values against function specifications and accepted reference alternatives. Unlike GTA's exact dictionary matching, it accepts any allowed reference alternative and supports a finer-grained diagnosis of incorrect values, omissions, and other reference mismatches.

We evaluate eight instruction-tuned models spanning all five families on 1,598 single-call queries from three BFCL categories. U uses BFCL's native JSON prompt mode; G additionally constrains decoding with a schema derived from $S_{t^{*}}$. Across $N = 12{,}784$ calls per condition, we measure schema validity and AST acceptance. In this controlled setting, AST acceptance assesses whether the complete argument set passes BFCL's reference checks, while retaining the native check of the generated function name.

\vspace{1mm}
\noindent
\textbf{Failure attribution.} We first ask what errors remain in schema-valid calls that still fail the reference check. BFCL returns one verdict per call and terminates at the first violation. We extend its checker to evaluate every parameter independently while leaving the whole-call verdict unchanged.

We identify argument errors deterministically against $S_{t^{*}}$ and the accepted reference answers, following the parameter error taxonomy \cite{xiong-etal-2025-butterfly}. A \emph{value error} is a generated parameter that passes BFCL's type check but matches no accepted reference value. Other errors concern omitted or extra parameters and schema or type violations. A call may contain both value and other errors.

\vspace{1mm}
\noindent
\textbf{Residual grouping.} We attribute the residual population $F$, defined as G calls that are schema-valid, rejected by the AST checker, and diagnosable at the argument level. We partition $F$ into \emph{value-only} (value errors with no other argument errors), \emph{value-plus-other} (value errors together with other argument errors), and \emph{non-value} (other argument errors without value errors). The full taxonomy and grouping criteria are detailed in Appendix~\ref{app:minimal:configuration}.

\vspace{1mm}
\noindent
\textbf{Argument structure.}
\label{sec:eval1:category}
We also examine whether errors labeled as value errors can be explained by nested structure. BFCL assigns each container a single verdict for its entire argument contents, so a reported value error may conceal a nested structural failure. We therefore compare value-error rates among type-correct \textbf{scalar parameters} (strings, integers, floats, and booleans) and \textbf{containers} (dictionaries and arrays). Scalars have no nested elements, allowing us to test whether value errors occur independently of this scoring ambiguity. These parameter-level rates cover generated arguments present in both schema and reference, including those in accepted calls; they are distinct from the call-level shares in $F$.

\subsection{Results and Interpretation}
Schema enforcement raises schema validity to 99.84\% under G, but increases pooled AST acceptance by only 2.56 percentage points (Table~\ref{tab:bfcl_main}). This improvement is driven by substantial gains in OLMo 2 7B and Ministral 3 8B, which outweigh the declines observed in the remaining six models. For these six models, schema enforcement introduces more errors than it corrects. Comparing predictions for the same queries under U and G, we find that 172 previously rejected calls become accepted, whereas 301 previously accepted calls become rejected. Of these 301 newly rejected calls, 291 still satisfy the schema. This illustrates a fundamental limitation of schema enforcement. While the schema defines which arguments and values are permissible, the user's request determines which are appropriate. For example, a schema-optional argument may be necessary to fulfill a particular request.

We next examine the composition of residual failures across all eight models. Within the residual population $F$, 72.21\% of calls contain only value errors, and 82.66\% contain at least one argument that passes BFCL's type check but matches no accepted reference value. Calls containing only value errors form a majority for every model, showing that this pattern is shared across models. Among other argument errors, omitted task-required parameters are the most frequent.

The scalar analysis shows that this finding cannot be explained by hidden structural errors inside containers. BFCL may label an entire container as a value error even when the underlying problem is a nested structural violation. To check whether our findings depend on this ambiguity, we examine scalar arguments, which have no nested structure. Under G, all evaluated scalars pass the type check, yet 8.55\% fail the value check (Table~\ref{tab:bfcl_scalar_container}). Scalars account for 96.5\% of the value errors in this comparison. Thus, most observed value errors occur in arguments where nested structural violations cannot explain the failure.



\begin{tcolorbox}[colback=blue!10, colframe=blue!10, breakable, boxrule=0pt, arc=0pt, left=2pt, right=2pt, top=2pt, bottom=2pt]
\underline{\textbf{Takeaway}:} \emph{After schema enforcement, most residual failures contain type-correct but incorrect argument values. These errors also occur in scalar arguments, so nested structural violations cannot fully explain them.}
\end{tcolorbox}

\section{Case Study: Does the Model Encode Value Correctness Before Generating Argument Values?}
\label{sec:probe}

\textbf{RQ3: Is argument value correctness decodable before generation?}
Section~\ref{sec:eval1:bfcl} identified incorrect values as the dominant residual after schema enforcement. We now ask whether hidden states predict these errors before the value is generated. Here, \emph{decodability} means that a predictor can read information about upcoming value correctness from hidden states. Detecting such a signal could help anticipate failures before value generation. We hypothesize that pre-value states contain this linearly decodable information and test both overall prediction and transfer across argument structures.

\subsection{Methodology}
We probe Llama-3.1-8B-Instruct, one of the models in Section~\ref{sec:eval1:bfcl} with the highest value error dominance, on ToolACE dataset~\cite{liu2025toolace}, a verified function-calling corpus of more than 20,000 APIs, which supports training and held-out evaluation. We label generated values by reference agreement and split 11,420 arguments by source group into disjoint training, validation, and test sets. A linear probe uses the residual-stream state at the token position immediately before the first value token, without observing the value:

\begin{equation}
p_j=\sigma\big(w^\top h_j^{(\ell^*)}+b\big).
\label{eq:probe}
\end{equation}

Here, $j$ indexes an argument, $h_j^{(\ell^*)}$ is its hidden state at the selected layer immediately before the first value token, and $p_j$ is the probe's estimated probability that the generated value will be correct; $\sigma$ is the logistic function. For example, in \texttt{get\_weather(\{"city": "Tokyo"\})}, the probe reads the state after the city key and separator, before the value begins. It therefore sees the preceding context but none of the city value.
We fit $w,b$ by $\ell_2$-regularized logistic regression, select layer, regularization, and threshold on validation data, and score errors by $1-p_j$.

\vspace{1mm}
\noindent
\textbf{Metrics.}
We treat wrong values as the positive class. Area under the receiver operating characteristic curve (AUROC) measures how well scores rank wrong values above correct ones (0.5: chance; 1: perfect). Average precision (AP) summarizes precision across recall levels, emphasizing detection of errors when they are rare. Higher values indicate better detection for both metrics.

\vspace{1mm}
\noindent
\textbf{Setup 1: Pooled prediction.}
To test overall error detection, we pool arguments across structures in the training and evaluation sets. We compare the probe with constant scores, shuffled labels, same-dimensional Gaussian features, and timing-matched next-token uncertainty (entropy and $1-\max_v p(v\mid\mathrm{prefix})$). We report error-positive AUROC and AP, with 95\% confidence intervals from 1,000 source-group bootstrap draws. Baseline details are provided in Appendix~\ref{app:minimal:probe:baseline}.


\vspace{1mm}
\noindent
\textbf{Setup 2: Prediction across argument structures.}
We use the two argument structures defined in Section~\ref{sec:eval1:category}: Scalar and Container. To test whether a probe trained on one structure can predict errors in the other, we train Scalar-only, Container-only, and Combined probes using equally sized, class-balanced training samples. Each probe is evaluated on the same fixed Scalar and Container test sets. We report mean AUROC over 50 training/validation resamples, with bootstrap 95\% confidence intervals over seed-level means. Unlike Setup 1, this setup controls training size and class balance.

\subsection{Results and Interpretation}
\begin{figure}[!t]
\vspace{-3mm}
\centering
\includegraphics[width=0.95\linewidth]{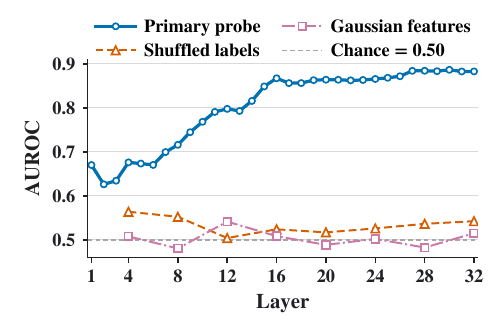}
\vspace{-3mm}
\caption{[Setup 1 Result] Pre-value probe validation AUROC by layer, with shuffled-label and Gaussian-feature controls. Dashed line: chance.}
\label{fig:probe_prevalue_layers}

\includegraphics[width=0.95\linewidth]{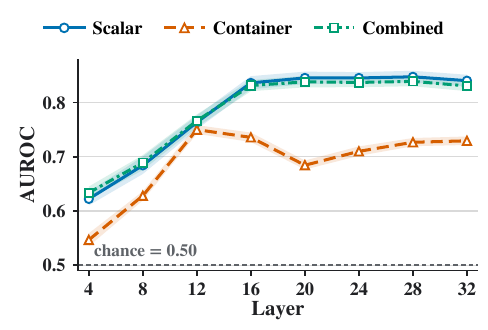}
\vspace{-1mm}
\caption{[Setup 2 Result] Validation AUROC by layer for Scalar, Container, and Combined probes (mean over 50 resamples, 95\% CI). Dashed line: chance.}
\label{fig:probe_category_layers}

\end{figure}

\vspace{1mm}
\noindent
\textbf{Setup 1: Correctness is linearly decodable.}
\label{sec:probe:prediction}
The pooled probe achieves 0.880 test AUROC, ranking wrong values above correct ones more reliably than either next-token uncertainty measure. Probes trained with shuffled labels or Gaussian features perform near chance (Table~\ref{tab:probe_main}; Figure~\ref{fig:probe_prevalue_layers}). These results indicate that pre-value hidden states contain information about upcoming value correctness that a linear probe can extract. Setup 2 tests whether a probe trained on one argument structure can also predict errors in the other.

\vspace{1mm}
\noindent
\textbf{Setup 2: Training on one structure predicts the other less effectively.}
On each test set, the probe trained on that argument structure outperforms the probe trained on the other by 0.14--0.17 AUROC (Table~\ref{tab:probe_transfer}). Combined training performs similarly to Scalar-only training on Scalar arguments but falls below Container-only training on Container arguments. Its validation AUROC also follows a similar pattern across layers to Scalar-only training (Figure~\ref{fig:probe_category_layers}). Thus, combining structures does not retain the predictive performance of separate training on both structures. These results suggest that error prediction may benefit from structure-specific probes or joint training designed to preserve performance across structures.

These results establish predictive association, rather than correction. Section~\ref{sec:steering} tests whether intervening on correctness-associated states improves generated values.

\begin{table}[t]
\centering
\vspace{-4mm}
\small
\setlength{\tabcolsep}{4pt}
\resizebox{\columnwidth}{!}{%
\begin{tabular}{@{}lrrrrr@{}}
\toprule
\textbf{Argument} & $D$ & \textbf{Type-correct} & \textbf{Value err.} & \textbf{Err. rate} & \textbf{Share} \\
 & & $S/D$ (\%) & $S-V$ & $\frac{S-V}{S}$ (\%) & (\%) \\
\midrule
Scalar    & 32,090 & 100.00 & 2,745 & 8.55 & 96.5 \\
Container &  1,078 &  96.94 &   101 & 9.67 &  3.5 \\
\midrule
Total     & 33,168 &  99.90 & 2,846 & 8.59 & 100.0 \\
\bottomrule
\end{tabular}%
}
\caption{Value errors by argument structure under G. $D$: generated arguments in both schema and reference; $S$: type-correct; $V$: value-correct.}
\label{tab:bfcl_scalar_container}
\end{table}

\begin{table}[t]
\centering
\small
\setlength{\tabcolsep}{4pt}
\begin{tabular}{@{}lcc@{}}
\toprule
\textbf{Score} & \textbf{AUROC} & \textbf{AP} \\
\midrule
Probe (pooled)               & \textbf{0.880} & \textbf{0.533} \\
Next-token entropy$^\dagger$ & 0.691 & 0.258 \\
$1-\max_v p(v)$$^\dagger$   & 0.681 & 0.197 \\
\midrule
Shuffled labels              & 0.509 & -- \\
Gaussian features            & 0.487 & -- \\
Constant-majority score      & 0.500 & 0.101 \\
Validation-prevalence score  & 0.500 & 0.101 \\
\bottomrule
\end{tabular}
\caption{Detection of wrong arguments on the ToolACE test set. $^\dagger$Next-token uncertainty at the probe position.}

\label{tab:probe_main}
\end{table}


\begin{table}[t]
\centering
\small
\setlength{\tabcolsep}{4pt}
\begin{tabular}{@{}lcc@{}}
\toprule
\textbf{Trained on} & \textbf{Scalar test} & \textbf{Container test} \\
 & ($n=1{,}942$) & ($n=128$) \\
\midrule
Scalar     & \textbf{0.821} {\scriptsize[0.817, 0.825]} & 0.607 {\scriptsize[0.590, 0.625]} \\
Container    & 0.680 {\scriptsize[0.670, 0.689]} & \textbf{0.780} {\scriptsize[0.766, 0.792]} \\
Combined & 0.819 {\scriptsize[0.814, 0.823]} & 0.621 {\scriptsize[0.606, 0.638]} \\
\bottomrule
\end{tabular}
\caption{Mean AUROC over 50 sampling seeds, with bootstrap 95\% CIs over seed-level means. Values are not directly comparable to Table~\ref{tab:probe_main}, which reports the single prespecified probe.}
\label{tab:probe_transfer}

\end{table}

\begin{tcolorbox}[colback=blue!10, colframe=blue!10, breakable, boxrule=0pt, arc=0pt, left=2pt, right=2pt, top=2pt, bottom=2pt]
\underline{\textbf{Takeaway}:} \emph{A linear probe predicts upcoming argument value errors before generation, but its readout transfers poorly between Scalar and Container arguments.}
\end{tcolorbox}

\section{Case Study: Distinguishing Structural and Semantic Repairs Under Steering}
\label{sec:steering}
\textbf{RQ4: Does decodability translate into controllability?}
Section~\ref{sec:probe} showed that pre-value hidden states
contain linearly decodable information about upcoming value
errors. Motivated by the linear representation hypothesis \cite{park2024linear}, which suggests that certain concepts
are represented as directions in hidden-state space, we ask
whether modifying these representations can improve argument
generation. Here, \emph{controllability} asks whether changing hidden states helps the model generate correct argument values.
We investigate this through \emph{activation steering}, which
adds a fixed vector to the model's hidden states during
generation to influence its output without updating model weights. Understanding whether these representations support correction could inform future test-time interventions for improving argument value generation.

\begin{figure*}[t]
\vspace{-10mm}
\centering
\includegraphics[width=1\textwidth]{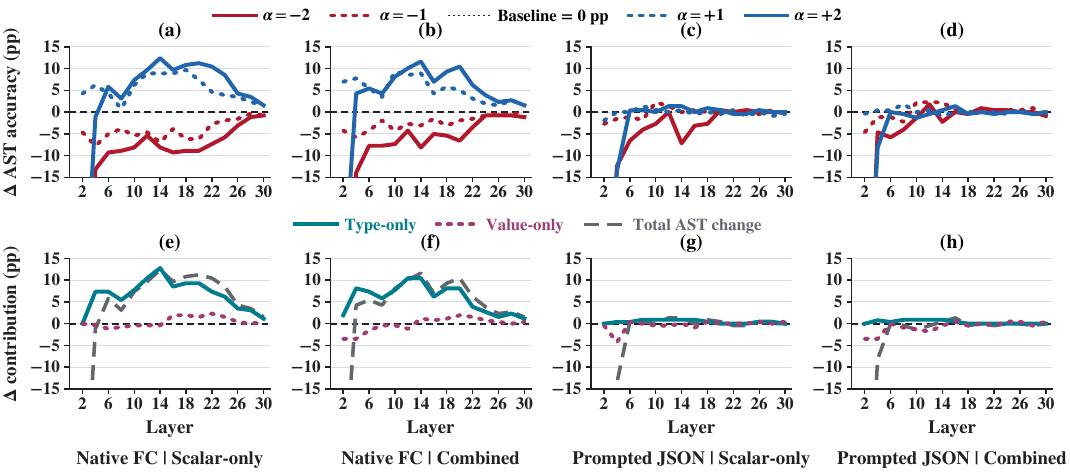}

\caption{
Layer-wise steering effects for Native FC and Prompted JSON, with Scalar-only and Combined scopes shown left to right in both rows. Panels \textbf{(a--d)} show AST accuracy change for each steering strength $\alpha$ across layers, relative to matched unsteered baselines. Panels \textbf{(e--h)} show how the $\alpha=+2$ change is composed across error types: type-only, value-only, and total AST change.
}
\label{fig:steering_analysis}

\end{figure*}

\subsection{Methodology}
\label{sec:steering:setup}
\paragraph{Evaluation setup.}
We use Llama-3.1-8B-Instruct from Section~\ref{sec:probe} as a single-model case study on the \texttt{live\_simple} category of BFCL. To isolate argument generation from tool selection, we provide the reference tool schema through either the model's designated tool interface (\emph{Native FC}) or text instructions requesting a JSON call (\emph{Prompted JSON}) without constrained decoding. We evaluate argument accuracy with BFCL's extended AST checker
and apply the parameter-level error attribution from
Section~\ref{sec:eval1:bfcl} to identify which argument errors
change under steering.


\paragraph{Activation Steering and Evaluation.}
Following contrastive activation addition~\cite{rimsky2024steering},
we construct a steering vector from the same labeled ToolACE
pre-value hidden-state archive used in Section~\ref{sec:probe}.
At each layer, we subtract the mean state for incorrect,
type-correct values from the mean state for values that are both type-correct and reference-correct, which we call the mean-difference direction. Intuitively, this vector points from states associated with
incorrect values toward those associated with correct values.
We form Scalar-only and Combined (Scalar and Container)
vectors, weighting the two structure-specific contrasts equally
for Combined and normalizing each resulting vector to unit length.
During generation, we apply:

\begin{equation}
\tilde{h}_t^{(\ell)} = h_t^{(\ell)} + \alpha v^{(\ell)},
\label{eq:activation_steering}
\end{equation}
where $h_t^{(\ell)}$ and $\tilde{h}_t^{(\ell)}$ are the original
and modified residual-stream states at generated-token position $t$
and layer $\ell$, $v^{(\ell)}$ is the unit steering direction,
and $\alpha$ controls the intervention's strength and sign.
We steer every generated token after the first and
sweep layers and strengths ($\alpha\in\{-2,-1,+1,+2\}$)
under Native FC and Prompted JSON.
Conceptually, positive $\alpha$ shifts hidden states toward the direction
associated with correct values, while negative $\alpha$
shifts them in the opposite direction, allowing us to test
whether these shifts improve or impair argument generation.
We further analyze the best observed Native FC configuration
using a logistic-regression direction and ten random
Gaussian directions under matched settings.


\subsection{Results and Interpretation}
\label{sec:steering:aggregate}

\paragraph{Steering improves accuracy primarily in Native FC.}
Figure~\ref{fig:steering_analysis} shows that positive
steering improves AST accuracy across a broad range of
middle layers in Native FC mode, with similar trends for
Scalar-only and Combined directions. In Native FC, increasing
$\alpha$ from $+1$ to $+2$ generally increases middle-layer
gains, whereas negative coefficients generally reduce accuracy.
For example, the Scalar-only direction at layer 14 improves
accuracy by 8.91 percentage points at $\alpha=+1$ and
12.40 points at $\alpha=+2$. Larger magnitude is not uniformly
beneficial: early-layer interventions with  $\alpha=+2$
can severely degrade accuracy in both modes. Prompted JSON
shows little consistent improvement across the tested strengths.
One plausible explanation is greater opportunity for repair in Native FC: its baseline accuracy is lower (51.9\% versus approximately 72.5\%).
Steering may therefore repair errors that are largely absent in Prompted JSON. Because the modes also differ in prompting, parsing, and token budgets, this experiment does not isolate the cause of the divergence.

\paragraph{Does the gain exceed that of random perturbations?}
To assess whether arbitrary directions can produce similar gains,
we hold the tasks, layer, strength, and decoding settings fixed
at the best observed Native FC configuration (Scalar-only,
layer 14, $\alpha=+2$) and vary the intervention direction.
Ten random Gaussian directions yield a mean accuracy gain
of 2.83 percentage points, ranging from $-3.88$ to $+6.20$,
compared with $+12.40$ for the mean-difference direction
(Table~\ref{tab:steering_controls_accuracy}).
Thus, random perturbations can improve accuracy, but none
of the tested directions matches the observed gain.
We also test a logistic-regression direction fitted to the
same labeled source states to examine whether a direction
trained to predict correctness also supports intervention.
It reduces accuracy by 4.65 percentage points, indicating
that a predictive direction need not improve generation
when used for steering. Because the configuration was selected
on these evaluation tasks, these comparisons are descriptive
rather than held-out confirmation. The baseline result and details are shown in Appendix~\ref{app:minimal:steering}.

\paragraph{Accuracy gains mainly reflect type repairs.}
To determine what steering improves, we compare
the same arguments generated with and without steering,
using the parameter-level failure attribution from
Section~\ref{sec:eval1:bfcl}.
We count both existing errors that steering corrects
and new errors that steering introduces.
Type-only failures concern an incorrect data type;
value-only failures concern an incorrect value
despite a correct data type.

Across layers, Native FC gains mainly reflect
type repairs, while value improvements are less
consistent (Figure~\ref{fig:steering_analysis}).
At the selected configuration, steering corrects
33 type-only failures and introduces no new ones.
It also corrects six value-only failures but
introduces seven new ones, leaving one more
value-only failure overall
(Table~\ref{tab:steering_peak_attribution}).
Thus, the net accuracy gain at this configuration
comes from type repairs, with no net improvement
in value-only failures.

Together with the predictive results in Section~\ref{sec:probe}, this analysis distinguishes evidence that value correctness is decodable from evidence that an intervention improves value generation. At the selected setting, steering improves aggregate accuracy without a net benefit from value-only repairs. Fine-grained attribution is therefore needed to determine whether accuracy gains reflect improvements in argument types, values, or both.

\begin{table}[t]
\centering
\small
\setlength{\tabcolsep}{3pt}
\begin{tabular}{@{}lrrr@{}}
\toprule
\multicolumn{4}{@{}l}{\textit{(a) Steering transitions}} \\
\textbf{Defect} & \textbf{Repairs} & \textbf{Regressions} & \textbf{Net} \\
\midrule
Type only & 33 & 0 & $+33$ \\
Value only & 6 & 7 & $-1$ \\
Total & 39 & 7 & $+32$ \\
\midrule
\multicolumn{4}{@{}l}{\textit{(b) Accuracy change from no steering (pp)}} \\
Mean-difference direction & \multicolumn{3}{r@{}}{$+12.40$} \\
Logistic regression & \multicolumn{3}{r@{}}{$-4.65$} \\
Random mean & \multicolumn{3}{r@{}}{$+2.83$} \\
Random range & \multicolumn{3}{r@{}}{$[-3.88,+6.20]$} \\
\bottomrule
\end{tabular}
\caption{Selected Native FC setting (Scalar-only, L14, $\alpha=+2$). Random summaries are computed over ten Gaussian directions.}
\label{tab:steering_peak_attribution}
\label{tab:steering_controls_accuracy}

\end{table}
\begin{tcolorbox}[colback=blue!10, colframe=blue!10, breakable, boxrule=0pt, arc=0pt, left=2pt, right=2pt, top=2pt, bottom=2pt]
\underline{\textbf{Takeaway}:} \emph{Activation steering can improve argument accuracy through structural rather than semantic repairs, highlighting the need for fine-grained evaluation of what actually improves, beyond aggregate accuracy.}
\end{tcolorbox}



\section{Conclusion and Future Work}

This study separates schema validity from value correctness to diagnose argument-generation failures. Across multiple model families, schema enforcement removes most structural failures, while incorrect values dominate the remaining diagnosable, schema-valid failures in BFCL. A Llama-3.1-8B-Instruct case study shows that upcoming correctness is predictable before value generation, although readouts transfer poorly across argument structures. The steering analysis demonstrates why fine-grained evaluation is necessary: gains in argument accuracy alone do not reveal which argument errors an intervention resolves. Together, these findings establish argument-level attribution as essential for identifying residual failures and assessing progress toward reliable tool use.

Future work should extend this analysis to multi-step
agent tasks to examine how argument-value errors affect
overall task success. Human judgment and execution-based
evaluation could complement reference matching by
recognizing valid alternative values.
Evaluating probes and steering across models and on
independent tasks would help establish whether the
observed findings generalize. Additional controls could
clarify whether the predictive signal reflects value
correctness specifically or broader argument correctness.
Building on these evaluations, future interventions
could target value generation directly and test whether
the signal can guide semantic repairs while preserving
already correct arguments.

\section{Acknowledgment}

\noindent\textbf{Funding:}
This project is supported by National Science Foundation (NSF) through CNS Award\# 2419588 and NSF IRES Award\# 2417064. 

\bibliographystyle{apalike}
{\small
\bibliography{latex/custom}}

\section*{\uppercase{Appendix}}
\begingroup
\renewcommand{\thesubsection}{\Alph{subsection}}
\renewcommand{\thesubsubsection}{\thesubsection.\arabic{subsubsection}}
\setcounter{subsection}{0}

\subsection{GTA Details}
\label{app:minimal:gta-prompts}

Section~\ref{sec:eval1:gta} uses GTA to test argument-schema enforcement while keeping the model's own tool selection fixed. Both conditions share the same cached Stage 1 output (Figure~\ref{fig:appendix-gta-stage1-prompt}): reasoning, selected tool, and argument draft. U evaluates this draft directly. G passes the draft to a second-stage repair prompt (Figure~\ref{fig:appendix-gta-stage2-prompt}) under grammar-constrained decoding, which instructs the model to fix structure without adding, removing, or changing values. Tool selection is therefore identical across conditions.

\subsubsection{Tool Selection, Drafting and Prompts}
Before argument repair, GTA Stage~1 selects a tool and drafts its arguments using the ReAct prompt in Figure~\ref{fig:appendix-gta-stage1-prompt}. The available tool descriptions and action names populate the placeholders, and the reference interaction history follows the system message. Manual inspection confirmed that Stage~2 preserved shared argument values in 99.83\% of these calls.

\begin{figure}[htbp]
\centering
\begin{tcolorbox}[colback=gray!8,colframe=gray!25,boxrule=0.3pt,arc=1mm,left=6pt,right=6pt,top=6pt,bottom=6pt,width=\columnwidth]
\small\raggedright
You are a assistant who can utilize external tools. \{tool\_description\}

To use a tool, please use the following format:\par
\textasciigrave\textasciigrave\textasciigrave\par
Thought:Think what you need to solve, do you need to use tools?\par
Action:the tool name, should be one of [\{action\_names\}]\par
Action Input:the input to the action\par
\textasciigrave\textasciigrave\textasciigrave

The response after utilizing tools should using the following format:\par
\textasciigrave\textasciigrave\textasciigrave\par
Response:the results after call the tool.\par
\textasciigrave\textasciigrave

If you already know the answer, or you do not need to use tools, please using the following format
to reply:\par
\textasciigrave\textasciigrave\textasciigrave\par
Thought:the thought process to get the final answer\par
Final Answer:final answer\par
\textasciigrave\textasciigrave\textasciigrave

Begin!
\end{tcolorbox}
\vspace{-2mm}
\caption{GTA prompts for tool selection and argument drafting (verbatim from GTA). }
\label{fig:appendix-gta-stage1-prompt}
\end{figure}

\begin{figure}[htbp]
\centering
\begin{tcolorbox}[colback=gray!8,colframe=gray!25,boxrule=0.3pt,arc=1mm,left=6pt,right=6pt,top=6pt,bottom=6pt,width=\columnwidth]
\small\raggedright
Fix only the structure of the following JSON so it is syntactically valid. Do not add, remove, or
change any key's value. If a key is missing, leave it out --- do not invent a value for it.

\{draft\}

Return only the JSON object.
\end{tcolorbox}
\vspace{-2mm}
\caption{GTA Stage~2 prompt for argument repair.}
\label{fig:appendix-gta-stage2-prompt}
\end{figure}

\subsubsection{Residual Structural Errors under GCD}
\label{app:gcd:edgecase}

Manual inspection revealed a recurring pattern: the decoder
repeated text within a JSON string until reaching the output
token limit, leaving the closing quote and brace ungenerated.
For example (line breaks added for display):
{\footnotesize
\begin{verbatim}
{"keywords": "animal leaping sea, jumping animal,
 jumping in animal sea, jumping in animal sea, ...
\end{verbatim}}
Each generated token remained compatible with the grammar,
but truncation prevented completion of a valid JSON object.

\subsection{BFCL Details}
\label{app:minimal:bfcl}

\subsubsection{Call-Generation Prompt}
\label{app:minimal:bfcl-prompt}

Section~\ref{sec:eval1:bfcl} uses BFCL to identify errors that remain after schema enforcement. Each query receives only the reference tool's documentation, so the model does not choose among competing tools. U generates the call freely; G additionally enforces a schema derived from the reference tool. Figure~\ref{fig:appendix-bfcl-policy} shows the shared call-generation prompt.

\begin{figure}[htbp]
\centering
\begin{tcolorbox}[colback=gray!8,colframe=gray!25,boxrule=0.3pt,arc=1mm,left=6pt,right=6pt,top=6pt,bottom=6pt,width=\columnwidth]
\small\raggedright
You are an expert in composing functions.You are given a question and a set of possible functions.
Based on the question, you will need to make one or more function/tool calls to achieve the purpose.
If none of the functions can be used, point it out. If the given question lacks the parameters
required by the function, also point it out.

You should only return the function calls in your response.

If you decide to invoke any of the function(s), you MUST put it in the format of
[\{\allowbreak"function":\allowbreak"func\_name1",\allowbreak"parameters":\allowbreak
\{\allowbreak"param1":\allowbreak"value1",\allowbreak"param2":\allowbreak"value2"...\}\},
\{\allowbreak"function":\allowbreak"func\_name2",\allowbreak"parameters":\allowbreak
\{\allowbreak"param":\allowbreak"value"\}\}].  You SHOULD NOT include any
other text in the response.

At each turn, you should try your best to complete the tasks requested by the user within the
current turn. Continue to output functions to call until you have fulfilled the user's request to
the best of your ability. Once you have no more functions to call, the system will consider the
current turn complete and proceed to the next turn or task.

Here is a list of functions in json format that you can invoke. \{reference function schema\}
\end{tcolorbox}
\caption{Prompt example for BFCL.}
\label{fig:appendix-bfcl-policy}
\end{figure}

\begin{table*}[t]
\vspace{-5mm}
\centering
\small
\setlength{\tabcolsep}{4pt}
\begin{tabular*}{\textwidth}{@{\extracolsep{\fill}}lp{0.23\textwidth}p{0.43\textwidth}r@{}}
\toprule
\textbf{Label} & \textbf{Error Type} & \textbf{Meaning} & \textbf{\% of $F$} \\
\midrule
MI & Missing information & An argument key--value pair needed to complete the task is missing. & 25.40 \\
PH & Hallucinated parameter name & A generated argument key is not listed in the reference tool's schema. & 0.00 \\
PR & Redundant parameter & 
An optional argument key--value pair is generated but absent from the reference answer. & 1.84 \\
SM & Specification mismatch & An argument value violates a required type, format, range, or other schema constraint. & 0.82 \\
TD & Task deviation & An argument value has the correct type but does not match any accepted reference value & 82.66 \\
\bottomrule
\end{tabular*}
\caption{BFCL error types among schema-valid, diagnosable failed calls ($F$). Percentages pool models; labels may overlap.}
\label{tab:bfcl_category_inventory}
\end{table*}

\begin{table*}[t]
\vspace{3mm}
\centering
\small
\renewcommand{\arraystretch}{0.95}
\setlength{\tabcolsep}{2pt}
\begin{tabular*}{\textwidth}{@{\extracolsep{\fill}}lrrrrrrr@{}}
\toprule
& \multicolumn{4}{c}{Overall performance} & \multicolumn{3}{c}{Error attribution} \\
\cmidrule(lr){2-5}\cmidrule(lr){6-8}
Treatment & Correct & Accuracy & RP/RG & $\Delta$ (pp) & Type & Value & Structural \\
\midrule
Mean-difference direction & 166/258 & 0.643 & 39/7 & +12.403 & 33/0 (+12.791) & 6/7 (-0.388) & 0/0 (+0.000) \\
Logistic regression & 122/258 & 0.473 & 4/16 & -4.651 & 1/9 (-3.101) & 3/7 (-1.550) & 0/0 (+0.000) \\
Random 101 & 132/258 & 0.512 & 4/6 & -0.775 & 1/2 (-0.388) & 3/4 (-0.388) & 0/0 (+0.000) \\
Random 102 & 137/258 & 0.531 & 9/6 & +1.163 & 2/1 (+0.388) & 6/5 (+0.388) & 1/0 (+0.388) \\
Random 103 & 147/258 & 0.570 & 17/4 & +5.039 & 14/1 (+5.039) & 3/3 (+0.000) & 0/0 (+0.000) \\
Random 104 & 145/258 & 0.562 & 15/4 & +4.264 & 9/0 (+3.488) & 4/4 (+0.000) & 2/0 (+0.775) \\
Random 105 & 150/258 & 0.581 & 20/4 & +6.202 & 14/0 (+5.426) & 5/4 (+0.388) & 1/0 (+0.388) \\
Random 106 & 148/258 & 0.574 & 22/8 & +5.426 & 18/0 (+6.977) & 3/7 (-1.550) & 1/0 (+0.388) \\
Random 107 & 124/258 & 0.481 & 2/12 & -3.876 & 1/3 (-0.775) & 0/8 (-3.101) & 1/0 (+0.388) \\
Random 108 & 141/258 & 0.547 & 10/3 & +2.713 & 6/0 (+2.326) & 3/3 (+0.000) & 1/0 (+0.388) \\
Random 109 & 147/258 & 0.570 & 15/2 & +5.039 & 13/0 (+5.039) & 2/2 (+0.000) & 0/0 (+0.000) \\
Random 110 & 142/258 & 0.550 & 12/4 & +3.101 & 5/0 (+1.938) & 6/3 (+1.163) & 1/0 (+0.388) \\
\bottomrule

\end{tabular*}
\caption{Native FC mode (Scalar-only, L14, $\alpha=+2$); baseline: 134/258 correct. Cells show repairs/regressions (net pp). A repair (RP) changes an incorrect baseline call to a correct one; a regression (RG) changes a correct call to an incorrect one. Random 106, 107, and 110 each include
one regression in the overall counts that is not attributed
to the three displayed error categories.}
\label{tab:steering-result}

\end{table*}

\subsubsection{Scoring Definitions}
\label{app:minimal:configuration}

Table~\ref{tab:bfcl_category_inventory} summarizes the five error types. Task-required arguments include schema-required keys and reference-present keys without an accepted omission alternative.

Among schema-valid, diagnosable calls rejected by BFCL, \emph{value-only} means task deviation without another error type; \emph{value-plus-other} means task deviation with another error type; and \emph{non-value} means other errors without task deviation. These groups are mutually exclusive. Each group's percentage divides its call count by the total number of these failed calls. \emph{At least one value error} combines the first two groups. Aggregated percentages pool call counts across models.

Parameter-level value-error rates instead divide type-correct value mismatches by all evaluated type-correct arguments present in both schema and reference. Unattributable failures remain in overall call accuracy but outside these diagnostic groups. Confidence intervals use query-level bootstrap resampling.

\subsection{Probe Details}
\label{app:minimal:probe}


\subsubsection{Baselines}
\label{app:minimal:probe:baseline}
Section~\ref{sec:probe} uses the baselines as follows.
\textbf{Constant scores} assign every argument the same score, using either the majority class or the validation error rate.
\textbf{Shuffled labels} train a probe with randomly reassigned correctness labels.
\textbf{Gaussian features} replace hidden states with random vectors of the same dimension.
\textbf{Next-token uncertainty} uses entropy (how spread out token probabilities are) and $1-\max_v p(v\mid\mathrm{prefix})$ (one minus the highest token probability), both measured at the probe position.

\subsection{Steering Details}
\label{app:minimal:steering}

\subsubsection{Controls and Error Attribution}
Section~\ref{sec:steering} compares mean-difference, logistic, and random steering directions on BFCL under matched settings. Table~\ref{tab:steering-result} reports accuracy and type, value, and structural error attribution in Native FC mode (Scalar-only, L14, $\alpha=+2$). A repair (RP) changes an incorrect baseline call to a correct one; a regression (RG) changes a correct call to an incorrect one. The selected setting is exploratory rather than held-out.


\end{document}